\ifdefined\XeTeXrevision\else\pdfoutput=1\fi
\documentclass[11pt]{article}
\usepackage[utf8]{inputenc}
\usepackage[T1]{fontenc}
\usepackage[letterpaper,margin=1in]{geometry}
\usepackage{newtxtext}
\usepackage[varvw]{newtxmath}
\usepackage{microtype}
\usepackage{graphicx}
\usepackage{booktabs}
\usepackage[font=small,labelfont=bf]{caption}
\usepackage[hidelinks]{hyperref}
\hypersetup{pdftitle={Lightweight Detection of AI-Generated Text Across Domains: A Comparative Study of TF-IDF and Sentence Embedding Classifiers on the HC3 Benchmark}, pdfauthor={Kriti Faujdar, Spurthi Tallam, Smit Kadvani}}
\title{\bfseries Lightweight Detection of AI-Generated Text Across Domains: A Comparative Study of TF-IDF and Sentence Embedding Classifiers on the HC3 Benchmark}
\author{%
\begin{tabular}[t]{c}Kriti Faujdar\thanks{Corresponding author.}\\ \small Independent Researcher\\ \small Seattle, USA\\ \small\texttt{kritifaujdar@gmail.com}\end{tabular}\and
\begin{tabular}[t]{c}Spurthi Tallam\\ \small Independent Researcher\\ \small New Jersey, USA\\ \small\texttt{spurthitallam@gmail.com}\end{tabular}\and
\begin{tabular}[t]{c}Smit Kadvani\\ \small Independent Researcher\\ \small San Francisco, USA\\ \small\texttt{smit.kadvani@gmail.com}\end{tabular}}
\date{}

\begin{document}
\maketitle

\begin{abstract}
Most detectors of text written by large language models (LLMs) use fine-tuned transformers or score text with a large language model, which needs a graphics processing unit (GPU). This paper compares five classifiers that run on a central processing unit (CPU): TF-IDF features with Logistic Regression, a Support Vector Machine (SVM), or XGBoost, and sentence embeddings with Logistic Regression or XGBoost. They are tested on five domains of the Human ChatGPT Comparison Corpus (HC3), with data split by question and forum templates removed from human Medicine answers. In-domain, TF-IDF+SVM has the highest mean F1-score (0.979 $\pm$ 0.001 over five splits). When the test domain differs from the training domain, mean F1 of the TF-IDF models drops to 0.72 to 0.77, while mean AUC-ROC stays at 0.89 to 0.90. Re-tuning only the decision threshold on 20 labelled target-domain answers recovers 38\% to 49\% of the F1 gap, or 27\% to 36\% when the imbalanced Open QA test set is left out. Tuning the embedding classifier or using a larger embedding model does not close its gap to TF-IDF. Removing collection artifacts changes F1 by less than 0.03, but in Open QA much of the signal is answer length. TF-IDF+LR trains in under one second and classifies about 8,500 answers per second on a laptop CPU, about 100 times faster than the embedding models. All results come from one dataset and one generator, the original ChatGPT.
\end{abstract}

\noindent\textbf{Keywords:} AI-generated text detection, large language models, ChatGPT, TF-IDF, sentence embeddings, cross-domain generalisation, HC3, natural language processing.

\section{Introduction}\label{sec:1}

Large language models (LLMs) such as ChatGPT write fluent text in many domains~\cite{ref1}, and telling their output apart from human writing matters for academic integrity and misinformation detection~\cite{ref2}.

Detectors fall into three groups: statistical methods based on perplexity or token entropy under a language model~\cite{ref3}, fine-tuned transformer classifiers~\cite{ref4}, and zero-shot methods that score text with a language model's own probabilities~\cite{ref5}. The last two usually need a GPU or access to the generating model. Work on a related problem, hallucination detection, found CPU-feasible detectors built on public models practical, although how useful they are depends strongly on the task~\cite{ref6}. Most detectors are also evaluated on one dataset or domain, which says little about how they behave on text from other domains.

This paper compares five CPU-feasible classifiers on the five domains of HC3~\cite{ref7}, with a question-level train-test split and forum templates removed from human Medicine answers. It reports full 5$\times$5 cross-domain matrices of F1-score and AUC-ROC for three classifiers over five random splits, and a threshold recalibration experiment that separates a shifted decision threshold from lost ranking ability. Further controls test the role of collection artifacts and answer length, check whether tuning or a larger embedding model changes the comparison, and measure CPU time and memory. A per-domain analysis of TF-IDF coefficients identifies recurring ChatGPT phrases and collection artifacts.

\section{Related Work}\label{sec:2}

GLTR~\cite{ref3} uses token rank and entropy under a language model and shows that generated text falls in more predictable regions of the distribution than human text. Solaiman et al.~\cite{ref4} released the GPT-2 Output Dataset with a fine-tuned RoBERTa detector. DetectGPT~\cite{ref5} measures the curvature of a model's log-probability around a text; Fast-DetectGPT~\cite{ref8} and Binoculars~\cite{ref9} cut its cost but still run a language model with about a billion parameters over each input. Watermarking~\cite{ref10} needs the model provider to embed a signal at generation time, so it does not cover text from arbitrary sources. Lighter detectors train standard classifiers on hand-crafted or count-based features: Fröhling and Zubiaga~\cite{ref11} detected GPT-2, GPT-3, and Grover text from linguistic feature statistics. Guo et al.~\cite{ref7} introduced HC3 with human evaluations, a linguistic comparison of the two classes, and detectors including a fine-tuned RoBERTa model.

Domain shift is a long-standing problem in natural language processing, especially in sentiment analysis~\cite{ref12}, and remedies include pivot features, adversarial training, and fine-tuned language models~\cite{ref13}. Probability estimates also become miscalibrated under dataset shift~\cite{ref14}, so a threshold set on one distribution may not suit another. For AI-generated text, Verma et al.~\cite{ref15} tested how the Ghostbuster detector generalises across domains and prompts, and multi-generator benchmarks such as M4~\cite{ref16}, MAGE~\cite{ref17}, and RAID~\cite{ref18} show that detectors degrade on unseen generators and domains. TF-IDF remains a strong text-classification baseline~\cite{ref19}, especially with SVMs~\cite{ref20}, because it keeps distinctive terms that sentence embeddings such as Sentence-BERT~\cite{ref21} may smooth away.

\section{Dataset}\label{sec:3}

\subsection{HC3 Overview}\label{sec:3.1}

HC3~\cite{ref7} pairs questions with human and ChatGPT answers in five domains: medical dialogue (from MedDialog), financial QA (from FiQA), open-domain QA (from WikiQA), Reddit's Explain Like I'm Five (ELI5) community, and Wikipedia articles on computer science and AI. It is publicly available on HuggingFace. Table~\ref{tab:1} gives the class counts after the Medicine template removal (Section~\ref{sec:3.3}) and a minimum length of 30 characters.

\begin{table}
\centering
\caption{HC3 dataset statistics per domain.}\label{tab:1}
\setlength{\tabcolsep}{5pt}
\small
\begin{tabular}{lcccc}
\toprule
Domain & Human & ChatGPT & Total & Characteristic \\
\midrule
Medicine & 1,211 & 1,334 & 2,545 & Clinical, forum replies \\
Finance & 3,929 & 4,502 & 8,431 & Structured, domain-specific \\
Open QA & 1,181 & 3,540 & 4,721 & Conversational, encyclopedic \\
Reddit ELI5 & 51,305 & 16,660 & 67,965 & Informal, diverse, community \\
Wiki CS/AI & 842 & 842 & 1,684 & Technical, encyclopedic \\
\bottomrule
\end{tabular}
\end{table}

Medicine pairs patient questions with short, informal replies from doctors on consultation forums, while ChatGPT's medical answers follow a fixed pattern of disclaimers and advice. In Open QA the human answers are Wikipedia sentences, so both classes are formal, but ChatGPT's answers are much longer (median 632 versus 158 characters). Reddit ELI5 is the most informal domain, and in Wiki CS/AI both classes are technical. When the data are split, Reddit ELI5 and Finance are capped at 5,000 answers (2,500 per class) by stratified random sampling; Table~\ref{tab:1} shows the counts before the cap.

\subsection{Train-Test Split}\label{sec:3.2}

Each domain is split by question into about 80\% training and 20\% test data, so all answers to a question fall on the same side and a classifier cannot use topical overlap. Questions are randomly assigned (seed 42) to five near-equal groups by stratified group partitioning, which keeps class proportions close to those of the full domain, and one group is the test set. The test sets have 509 (Medicine), 1,001 (Finance), 945 (Open QA), 1,000 (Reddit ELI5), and 338 (Wiki CS/AI) answers. Only Open QA's test set is imbalanced (75\% ChatGPT): always predicting ChatGPT scores F1 = 0.86 there, against about 0.67 in the balanced domains.

\subsection{Removing Response Templates in Medicine}\label{sec:3.3}

Human Medicine answers come wrapped in forum templates: 86\% begin with a greeting such as ``Hi, thanks for your query'', and 39\% end with a sign-off, a doctor's name, or contact details. Only 0.3\% of ChatGPT answers begin with a greeting, so a classifier could separate the classes without reading the medical content. Rule-based patterns strip these greetings, sign-offs, signatures, URLs, e-mail addresses, and phone numbers from human answers. Afterwards, 1.8\% of human answers begin with a greeting and 3.9\% end with a sign-off, and 35 fall below the minimum length and are dropped. ChatGPT answers are unchanged.

\section{Methodology}\label{sec:4}

\subsection{Features and Classifiers}\label{sec:4.1}

TF-IDF features use up to 20,000 unigrams and bigrams, sublinear term frequency, and a minimum document frequency of 2. Sentence embeddings (SBERT) come from all-MiniLM-L6-v2~\cite{ref21}, a Sentence-BERT model with about 22 million parameters and 384-dimensional output. The five classifiers are TF-IDF+LR (L2-regularised logistic regression, C=1.0, LBFGS solver), TF-IDF+SVM (LinearSVC, C=1.0, with Platt scaling for probabilities), TF-IDF+XGB (XGBoost with 200 trees, learning rate 0.1, and maximum depth 5), and SBERT+LR and SBERT+XGB, which apply the same settings to the embeddings.

\subsection{Evaluation}\label{sec:4.2}

F1-score (positive class = ChatGPT) is the main metric, since a false positive flags human text as AI-generated and a false negative misses AI-generated text. AUC-ROC measures how well a model ranks the two classes, independent of the threshold. For the cross-domain analysis, TF-IDF+LR, TF-IDF+SVM, and SBERT+LR are trained on each domain in turn and tested, without adaptation, on all five test splits. The mean of the off-diagonal entries of each 5$\times$5 matrix summarises cross-domain performance.

\subsection{Threshold Recalibration}\label{sec:4.3}

Each cross-domain classifier is kept fixed and only its decision threshold is re-tuned. For training domain A and test domain B, n labelled answers (n = 20, 50, or 100) are drawn by stratified sampling from B's training split, which shares no questions with B's test set. The threshold that maximises F1 on the sample is applied to B's test set, and each setting is averaged over 20 samples. An oracle threshold tuned on B's test set gives the upper bound for any threshold change. The share of the gap recovered is the gain over the default threshold divided by the difference between mean in-domain and mean cross-domain F1. Results are also given with Open QA left out as a test domain, because on its 75\% ChatGPT test set a lower threshold gains F1 just by predicting the majority class more often.

\subsection{Implementation Details}\label{sec:4.4}

Hyperparameters are fixed in advance; Section~\ref{sec:5.3} tests tuning. Predictions use a ChatGPT probability threshold of 0.5 unless stated otherwise, and the SVM's Platt scaling is fitted by five-fold cross-validation on the training split. The TF-IDF vocabulary is fitted on training data only, and SBERT truncates inputs at 256 word-piece tokens. Tables 2, 3, 4, 6, and 7 use the seed-42 split. The in-domain and cross-domain experiments, including recalibration with n = 20 and the oracle, are repeated over seeds 42 to 46 and reported as mean $\pm$ standard deviation. The code uses Python 3.9, scikit-learn 1.6.1, XGBoost 2.1.4, and sentence-transformers 5.1.2 on the CPU of an Apple M4 laptop, with no GPU. Sentence encoding runs on one CPU thread, and the main in-domain and cross-domain experiments take about 20 minutes.

\section{In-Domain Results}\label{sec:5}

\subsection{Overall Performance}\label{sec:5.1}

Table~\ref{tab:2} gives in-domain F1-scores and AUC-ROC for all five models.

\begin{table}
\centering
\caption{In-domain results on HC3 (F1-score / AUC-ROC; best per domain in bold).}\label{tab:2}
\setlength{\tabcolsep}{3pt}
\scriptsize
\begin{tabular}{lcccccc}
\toprule
Model & Medicine & Finance & \begin{tabular}[b]{@{}c@{}}Open\\QA\end{tabular} & \begin{tabular}[b]{@{}c@{}}Reddit\\ELI5\end{tabular} & \begin{tabular}[b]{@{}c@{}}Wiki\\CS/AI\end{tabular} & \begin{tabular}[b]{@{}c@{}}Mean\\F1\end{tabular} \\
\midrule
TF-IDF + LR & \textbf{1.000} / \textbf{1.000} & \textbf{0.988} / 0.998 & 0.924 / 0.984 & 0.964 / 0.995 & 0.934 / 0.982 & 0.962 \\
TF-IDF + SVM & \textbf{1.000} / \textbf{1.000} & 0.987 / \textbf{0.999} & \textbf{0.966} / \textbf{0.989} & \textbf{0.974} / \textbf{0.998} & \textbf{0.961} / \textbf{0.988} & \textbf{0.978} \\
TF-IDF + XGB & 0.991 / \textbf{1.000} & 0.973 / 0.997 & 0.961 / 0.986 & 0.966 / 0.995 & 0.897 / 0.951 & 0.958 \\
SBERT + LR & 0.927 / 0.972 & 0.899 / 0.951 & 0.902 / 0.913 & 0.840 / 0.924 & 0.816 / 0.889 & 0.877 \\
SBERT + XGB & 0.922 / 0.976 & 0.893 / 0.951 & 0.944 / 0.965 & 0.857 / 0.924 & 0.801 / 0.887 & 0.884 \\
\bottomrule
\end{tabular}
\end{table}

TF-IDF+SVM has the highest mean F1 (0.978) and the best or tied-best F1 in four of five domains. TF-IDF+LR (0.962) and TF-IDF+XGB (0.958) follow, and the SBERT models trail by about 0.1 (0.877 and 0.884). The best TF-IDF model beats both SBERT models in every domain. The one case where an SBERT model beats a TF-IDF model in F1 is Open QA, where SBERT+XGB (0.944) exceeds TF-IDF+LR (0.924) but not TF-IDF+SVM (0.966) or TF-IDF+XGB (0.961). Open QA F1-scores are inflated by its 75\% ChatGPT test set (Section~\ref{sec:3.2}), and in AUC-ROC, which ignores class balance and threshold, all TF-IDF models beat both SBERT models there too (0.984 to 0.989, against 0.913 and 0.965).

Over five question-level splits (seeds 42 to 46), mean F1 is 0.979 $\pm$ 0.001 for TF-IDF+SVM, 0.966 $\pm$ 0.003 for TF-IDF+LR, 0.959 $\pm$ 0.003 for TF-IDF+XGB, 0.877 $\pm$ 0.004 for SBERT+LR, and 0.874 $\pm$ 0.010 for SBERT+XGB. The TF-IDF models keep the same order in every split, the SBERT models (less than 0.02 apart) swap places, and no model has a per-domain F1 standard deviation above 0.018. One explanation for TF-IDF's lead, not tested here, is that ChatGPT's habits of hedging, enumeration, and advisory phrasing are lexical, so n-grams capture them, while sentence embeddings are built to ignore surface phrasing and human and ChatGPT answers to the same question share a topic.

\subsection{Domain Difficulty}\label{sec:5.2}

Averaged over the five models, F1 is highest in Medicine (0.968), followed by Finance (0.948), Open QA (0.939), Reddit ELI5 (0.920), and Wiki CS/AI (0.882); mean AUC-ROC is 0.989, 0.979, 0.967, 0.967, and 0.939. TF-IDF+LR and TF-IDF+SVM reach F1 = 1.000 on Medicine even after template removal (Section~\ref{sec:7} examines why). For example, ``important to'' appears in 87\% of ChatGPT Medicine answers and 0.7\% of human ones, and ``healthcare provider'' in 53\% and none. In Wiki CS/AI both classes are technical and share much of their vocabulary; the SBERT models fall to F1 = 0.816 and 0.801 there, while TF-IDF+SVM keeps 0.961.

\subsection{Tuning and a Larger Embedding Model}\label{sec:5.3}

The settings in Table~\ref{tab:2} are untuned. To check whether this favours TF-IDF, the regularisation strength C of TF-IDF+LR and SBERT+LR was chosen from {0.01, 0.1, 1, 10, 100} by five-fold cross-validation on each training split, with folds grouped by question. Tuning raises mean F1 from 0.962 to 0.978 for TF-IDF+LR and from 0.877 to 0.895 for SBERT+LR, so the gap stays near 0.08. A larger encoder, all-mpnet-base-v2 (about 110 million parameters, 768 dimensions), gives mean in-domain F1 of 0.882 with LR and 0.861 with XGBoost, close to MiniLM. Across domains, mpnet+LR has mean F1 0.673 and AUC-ROC 0.755, against 0.709 and 0.762 for MiniLM. The TF-IDF lead therefore holds for a tuned classifier and a second encoder, although neither encoder was fine-tuned.

\subsection{Runtime and Memory}\label{sec:5.4}

Table~\ref{tab:3} gives CPU cost on the Reddit ELI5 split (4,000 training and 1,000 test answers) as the median of three runs, with each model in its own process.

\begin{table}
\centering
\caption{CPU training time, inference speed, and peak memory on Reddit ELI5 (Apple M4 laptop; sentence encoding on one thread).}\label{tab:3}
\setlength{\tabcolsep}{5pt}
\small
\begin{tabular}{lccc}
\toprule
Model & Training time (s) & Inference (answers/s) & Peak memory (MB) \\
\midrule
TF-IDF + LR & 0.64 & 8,468 & 557 \\
TF-IDF + SVM & 0.61 & 12,847 & 573 \\
TF-IDF + XGB & 4.82 & 6,875 & 1,105 \\
SBERT + LR & 46.12 & 86 & 1,045 \\
SBERT + XGB & 48.52 & 85 & 1,207 \\
\bottomrule
\end{tabular}
\end{table}

The TF-IDF models train in under 5 seconds and classify about 6,900 to 12,800 answers per second, 80 to 150 times faster than the SBERT models, which spend almost all their time on single-threaded encoding. Peak memory, including the Python libraries, is at most 1.2 GB. The larger mpnet encoder handles 16 answers per second, against about 85 for MiniLM. Fine-tuned RoBERTa detectors~\cite{ref7} and zero-shot detectors that run a billion-parameter language model over each input~\cite{ref5,ref9} cost more again; they were not measured here.

\section{Cross-Domain Generalisation Analysis}\label{sec:6}

\subsection{Transfer Matrix Results}\label{sec:6.1}

Table~\ref{tab:4} gives F1-score and AUC-ROC for every pair of training and test domains.

\begin{table}
\centering
\caption{Cross-domain results for all three models (F1-score / AUC-ROC). Rows are training domains, columns are test domains, and in-domain results are in bold.}\label{tab:4}
\setlength{\tabcolsep}{3pt}
\scriptsize
\begin{tabular}{lcccccc}
\toprule
Model & Train & Medicine & Finance & \begin{tabular}[b]{@{}c@{}}Open\\QA\end{tabular} & \begin{tabular}[b]{@{}c@{}}Reddit\\ELI5\end{tabular} & \begin{tabular}[b]{@{}c@{}}Wiki\\CS/AI\end{tabular} \\
\midrule
TF-IDF + LR & Medicine & \textbf{1.000 / 1.000} & 0.836 / 0.974 & 0.349 / 0.883 & 0.491 / 0.915 & 0.542 / 0.764 \\
 & Finance & 0.983 / 0.999 & \textbf{0.988 / 0.998} & 0.599 / 0.736 & 0.574 / 0.910 & 0.758 / 0.842 \\
 & Open QA & 0.691 / 0.945 & 0.668 / 0.737 & \textbf{0.924 / 0.984} & 0.683 / 0.849 & 0.680 / 0.826 \\
 & Reddit ELI5 & 0.935 / 0.990 & 0.947 / 0.983 & 0.747 / 0.880 & \textbf{0.964 / 0.995} & 0.741 / 0.842 \\
 & Wiki CS/AI & 0.876 / 0.963 & 0.835 / 0.920 & 0.613 / 0.865 & 0.819 / 0.905 & \textbf{0.934 / 0.982} \\
TF-IDF + SVM & Medicine & \textbf{1.000 / 1.000} & 0.911 / 0.975 & 0.457 / 0.887 & 0.614 / 0.919 & 0.646 / 0.772 \\
 & Finance & 0.982 / 1.000 & \textbf{0.987 / 0.999} & 0.680 / 0.775 & 0.674 / 0.930 & 0.783 / 0.867 \\
 & Open QA & 0.713 / 0.940 & 0.674 / 0.723 & \textbf{0.966 / 0.989} & 0.711 / 0.845 & 0.703 / 0.808 \\
 & Reddit ELI5 & 0.960 / 0.997 & 0.945 / 0.988 & 0.800 / 0.905 & \textbf{0.974 / 0.998} & 0.792 / 0.891 \\
 & Wiki CS/AI & 0.821 / 0.964 & 0.806 / 0.929 & 0.745 / 0.889 & 0.816 / 0.910 & \textbf{0.961 / 0.988} \\
SBERT + LR & Medicine & \textbf{0.927 / 0.972} & 0.700 / 0.779 & 0.811 / 0.693 & 0.717 / 0.784 & 0.668 / 0.642 \\
 & Finance & 0.728 / 0.741 & \textbf{0.899 / 0.951} & 0.779 / 0.709 & 0.765 / 0.842 & 0.673 / 0.710 \\
 & Open QA & 0.681 / 0.745 & 0.682 / 0.790 & \textbf{0.902 / 0.913} & 0.704 / 0.841 & 0.702 / 0.751 \\
 & Reddit ELI5 & 0.727 / 0.770 & 0.794 / 0.889 & 0.605 / 0.791 & \textbf{0.840 / 0.924} & 0.694 / 0.712 \\
 & Wiki CS/AI & 0.607 / 0.730 & 0.715 / 0.781 & 0.716 / 0.784 & 0.720 / 0.764 & \textbf{0.816 / 0.889} \\
\bottomrule
\end{tabular}
\end{table}

Reddit ELI5 is the best training domain for both TF-IDF models (mean off-diagonal F1 0.843 for TF-IDF+LR and 0.874 for TF-IDF+SVM). Size does not explain this: after the cap, Finance also has about 4,000 training answers, yet Finance-trained TF-IDF+LR reaches only 0.729. The wider range of questions and writing styles in Reddit ELI5 may explain it, though this was not tested. For SBERT+LR the advantage disappears (0.705, against 0.736 for Finance).

Medicine is the worst training domain for TF-IDF+LR (0.555), and Medicine$\rightarrow$\allowbreak{}Open QA is the worst pair (F1 = 0.349). The Medicine model's strongest ChatGPT features are medical advisory terms (``healthcare'', ``provider'', ``important to''; Fig.~\ref{fig:1}), which are rare in open-domain answers. Transfer is also asymmetric: Finance$\rightarrow$\allowbreak{}Medicine reaches F1 = 0.983 but Medicine$\rightarrow$\allowbreak{}Finance only 0.836, possibly because the Finance model's top ChatGPT features include general advisory markers (``important to'', ``may'') that also occur in ChatGPT's medical answers.

AUC-ROC drops much less than F1. Medicine$\rightarrow$\allowbreak{}Open QA still has AUC-ROC = 0.883: the classifier labels only 16\% of Open QA answers as ChatGPT, all of them correctly (precision 1.000, recall 0.212), so its threshold is far too strict for the new domain.

\subsection{Generalisation Gap Analysis}\label{sec:6.2}

Table~\ref{tab:5} gives mean in-domain and cross-domain performance over the five splits. The seed-42 values behind Table~\ref{tab:4} differ from these means by at most 0.01.

\begin{table}
\centering
\caption{Mean in-domain (diagonal) and cross-domain (off-diagonal) performance, mean $\pm$ standard deviation over five question-level splits.}\label{tab:5}
\setlength{\tabcolsep}{3pt}
\scriptsize
\begin{tabular}{lcccccc}
\toprule
Model & \begin{tabular}[b]{@{}c@{}}In-domain\\F1\end{tabular} & \begin{tabular}[b]{@{}c@{}}Cross-domain\\F1\end{tabular} & \begin{tabular}[b]{@{}c@{}}F1\\gap\end{tabular} & \begin{tabular}[b]{@{}c@{}}In-domain\\AUC-ROC\end{tabular} & \begin{tabular}[b]{@{}c@{}}Cross-domain\\AUC-ROC\end{tabular} & \begin{tabular}[b]{@{}c@{}}AUC-ROC\\gap\end{tabular} \\
\midrule
TF-IDF + LR & 0.966 $\pm$ 0.003 & 0.719 $\pm$ 0.002 & 0.247 $\pm$ 0.003 & 0.993 $\pm$ 0.001 & 0.894 $\pm$ 0.005 & 0.099 $\pm$ 0.004 \\
TF-IDF + SVM & 0.979 $\pm$ 0.001 & 0.766 $\pm$ 0.003 & 0.212 $\pm$ 0.002 & 0.995 $\pm$ 0.000 & 0.902 $\pm$ 0.004 & 0.093 $\pm$ 0.004 \\
SBERT + LR & 0.877 $\pm$ 0.004 & 0.716 $\pm$ 0.005 & 0.160 $\pm$ 0.005 & 0.928 $\pm$ 0.003 & 0.766 $\pm$ 0.004 & 0.163 $\pm$ 0.004 \\
\bottomrule
\end{tabular}
\end{table}

Every model loses 0.16 to 0.25 in F1 when the test domain changes, and SBERT+LR loses least. In AUC-ROC, the TF-IDF models keep 0.894 and 0.902 across domains, about 0.10 below their in-domain scores, while SBERT+LR falls to 0.766, a loss of 0.163. No standard deviation exceeds 0.005, far below these differences. SBERT's smaller F1 gap comes from its lower in-domain ceiling; in ranking quality, TF-IDF features transfer better.

By test domain, Open QA has the lowest mean cross-domain F1 for the TF-IDF models (0.577 for TF-IDF+LR and 0.670 for TF-IDF+SVM), below the 0.86 that a constant ChatGPT prediction would score. SBERT+LR scores a higher F1 there (0.728) but ranks Open QA answers worse (AUC-ROC 0.744, against 0.841 and 0.864).

\subsection{Threshold Recalibration}\label{sec:6.3}

Table~\ref{tab:6} shows how much cross-domain F1 returns when only the threshold is re-tuned (Section~\ref{sec:4.3}).

\begin{table}
\centering
\caption{Mean cross-domain F1 after re-tuning only the decision threshold, with the share of the F1 gap recovered in parentheses. The n-sample settings use n labelled target-domain answers (mean over 20 samples). ``Without Open QA'' leaves Open QA out as a test domain.}\label{tab:6}
\setlength{\tabcolsep}{3pt}
\scriptsize
\begin{tabular}{lcccccc}
\toprule
Model & \begin{tabular}[b]{@{}c@{}}Test\\domains\end{tabular} & \begin{tabular}[b]{@{}c@{}}Default\\threshold\end{tabular} & \begin{tabular}[b]{@{}c@{}}n\\= 20\end{tabular} & \begin{tabular}[b]{@{}c@{}}n\\= 50\end{tabular} & \begin{tabular}[b]{@{}c@{}}n\\= 100\end{tabular} & Oracle \\
\midrule
TF-IDF + LR & All & 0.718 & 0.837 (49\%) & 0.840 (50\%) & 0.848 (53\%) & 0.859 (58\%) \\
 & Without Open QA & 0.754 & 0.832 (36\%) & 0.836 (38\%) & 0.843 (41\%) & 0.854 (46\%) \\
TF-IDF + SVM & All & 0.762 & 0.844 (38\%) & 0.849 (40\%) & 0.854 (43\%) & 0.866 (48\%) \\
 & Without Open QA & 0.784 & 0.838 (27\%) & 0.844 (31\%) & 0.849 (33\%) & 0.860 (39\%) \\
SBERT + LR & All & 0.709 & 0.732 (14\%) & 0.741 (19\%) & 0.748 (23\%) & 0.765 (33\%) \\
 & Without Open QA & 0.705 & 0.706 (1\%) & 0.714 (5\%) & 0.722 (10\%) & 0.739 (21\%) \\
\bottomrule
\end{tabular}
\end{table}

With 20 labelled target-domain answers, mean cross-domain F1 rises from 0.718 to 0.837 for TF-IDF+LR and from 0.762 to 0.844 for TF-IDF+SVM, recovering 49\% and 38\% of the gap. Per pair, the standard deviation across the 20 samples is about 0.02 for the TF-IDF models (0.04 for SBERT+LR), and 100 answers add about one point. Medicine$\rightarrow$\allowbreak{}Open QA gains most, from 0.349 to 0.874. Part of the gain comes from Open QA, where a lower threshold shifts predictions towards the majority class; without it, 20 answers recover 36\% (TF-IDF+LR), 27\% (TF-IDF+SVM), and 1\% (SBERT+LR). Over five splits, 20 answers recover 49 $\pm$ 2\% and 38 $\pm$ 2\% for the TF-IDF models (36 $\pm$ 2\% and 28 $\pm$ 2\% without Open QA) and 14 $\pm$ 1\% for SBERT+LR. Even the oracle threshold recovers only 48\% to 58\% of the gap (59 $\pm$ 2\% for TF-IDF+LR over five splits). The remainder is lost ranking quality, which no threshold can fix, so recalibration is a cheap partial fix for TF-IDF classifiers and does little for SBERT+LR.

\section{Controls for Collection Artifacts and Answer Length}\label{sec:7}

Some strong human features are traces of how the text was collected (Section~\ref{sec:8}). Table~\ref{tab:7} summarises three controls for such artifacts and for answer length.

\begin{table}
\centering
\caption{Artifact and length controls on the seed-42 split (F1-score / AUC-ROC). Length only: logistic regression on log character and word counts. Normalised: artifacts removed from all answers. Matched: test subset of n answers with human and ChatGPT answers balanced within each word-count decile.}\label{tab:7}
\setlength{\tabcolsep}{3pt}
\scriptsize
\begin{tabular}{lcccccc}
\toprule
Domain & \begin{tabular}[b]{@{}c@{}}n\\matched\end{tabular} & \begin{tabular}[b]{@{}c@{}}Length\\only\end{tabular} & TF-IDF+SVM & \begin{tabular}[b]{@{}c@{}}TF-IDF+SVM\\normalised\end{tabular} & \begin{tabular}[b]{@{}c@{}}TF-IDF+SVM\\matched\end{tabular} & \begin{tabular}[b]{@{}c@{}}SBERT+LR\\matched\end{tabular} \\
\midrule
Medicine & 110 & 0.908 / 0.930 & 1.000 / 1.000 & 1.000 / 1.000 & 1.000 / 1.000 & 0.818 / 0.924 \\
Finance & 480 & 0.744 / 0.759 & 0.987 / 0.999 & 0.987 / 0.999 & 0.977 / 0.998 & 0.898 / 0.942 \\
Open QA & 160 & 0.941 / 0.955 & 0.966 / 0.989 & 0.966 / 0.989 & 0.857 / 0.936 & 0.706 / 0.733 \\
Reddit ELI5 & 408 & 0.889 / 0.948 & 0.974 / 0.998 & 0.978 / 0.998 & 0.973 / 0.997 & 0.821 / 0.905 \\
Wiki CS/AI & 194 & 0.645 / 0.697 & 0.961 / 0.988 & 0.962 / 0.988 & 0.938 / 0.980 & 0.789 / 0.862 \\
\bottomrule
\end{tabular}
\end{table}

The first control normalises the text. Link placeholders (url\_0) are removed, pre-tokenised contractions and punctuation (``ca n't'', ``word .'') are rejoined, Wikipedia math markup (displaystyle) is stripped, and all in-domain and cross-domain experiments are rerun. In-domain F1 changes by at most 0.007 for the TF-IDF models and 0.028 for the SBERT models, and mean cross-domain F1 by at most 0.001 for any model (0.028 for any single pair). Punctuation spacing is invisible to both feature sets, because the TF-IDF tokenizer ignores punctuation and the SBERT tokenizer splits it off.

The second control is answer length. Length alone is a strong cue in Open QA (F1 0.941, AUC-ROC 0.955), Medicine (0.908), and Reddit ELI5 (0.889), and a weak one in Finance (0.744) and Wiki CS/AI (0.645). On length-matched test sets, AUC-ROC outside Open QA drops by at most 0.012 for TF-IDF+LR and TF-IDF+SVM and at most 0.05 for the SBERT models. In Open QA it falls from 0.989 to 0.936 for TF-IDF+SVM and from 0.913 to 0.733 for SBERT+LR, so much of the Open QA signal is length, and for SBERT+LR most of it.

The third control concerns Medicine. TF-IDF+LR and TF-IDF+SVM keep F1 = 1.000 on normalised and on length-matched Medicine. After the 200 TF-IDF features with the largest absolute coefficients are removed and the model is retrained, F1 is still 0.996, and after 1,000 are removed it is 0.979. The separation is spread over much of the vocabulary, which fits the gap in register between short forum replies from doctors and ChatGPT's long advisory answers. It is a property of this dataset and is no evidence that AI-generated medical text is easy to detect in general.

\section{Linguistic Feature Analysis}\label{sec:8}

\begin{figure}
\centering
\includegraphics[width=0.72\textwidth]{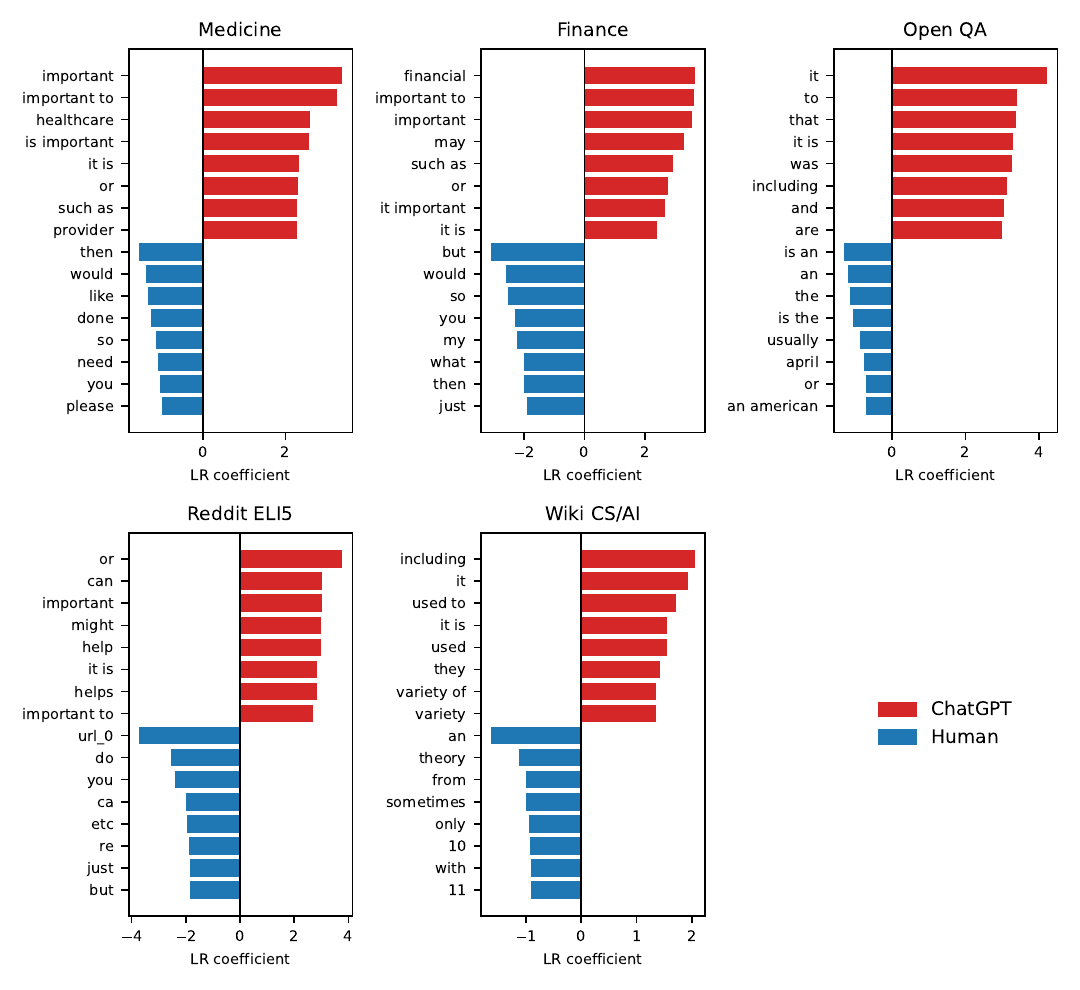}
\caption{Top TF-IDF+LR features per domain. Positive coefficients indicate ChatGPT text; negative coefficients indicate human text.}\label{fig:1}
\end{figure}

Fig.~\ref{fig:1} shows the eight TF-IDF+LR features with the largest positive (ChatGPT) and negative (human) coefficients in each domain.

Several ChatGPT features recur. ``It is'' is in the top eight in all five domains, ``important to'' in Medicine, Finance, and Reddit ELI5, ``such as'' in Medicine and Finance, and ``including'' in Open QA and Wiki CS/AI. Other top ChatGPT features are hedging and advisory words (``may'' in Finance; ``can'', ``might'', and ``help'' in Reddit ELI5) and, in Wiki CS/AI, ``variety of'' and ``used to''. The largest ChatGPT coefficient ranges from 2.1 in Wiki CS/AI, the hardest domain, to 4.2 in Open QA, where the top ChatGPT features are function words (``it'', ``to'', ``that'', ``was''). This hints that sentence construction matters more than vocabulary in Open QA, alongside answer length (Section~\ref{sec:7}).

The top human features differ by domain, and several are traces of how the text was collected. In Medicine and Finance they are informal, direct words (``then'', ``would'', ``so'', ``you''). In Open QA and Wiki CS/AI, where the human answers are Wikipedia text, they are definitional patterns (``is an'', ``an'', ``is the''); just outside the figure, the Wiki CS/AI human features ``displaystyle'' (from math markup) and ``the term'' rank 9th and 11th. In Reddit ELI5 the top human feature is ``url\_0'', a link placeholder in 13\% of human answers, followed by ``ca'' and ``re'', fragments of pre-tokenised contractions (``ca n't'', ``you 're''). Of the human answers, 39\% contain a pre-tokenised ``n't'', and no ChatGPT answer does. The recurring ChatGPT phrases may carry cross-domain transfer. The artifacts do not explain the degradation in Section~\ref{sec:6}: removing them changes mean cross-domain F1 by at most 0.001 (Section~\ref{sec:7}).

\section{Limitations}\label{sec:9}

The study uses one dataset and one generator. HC3's ChatGPT answers come from the original ChatGPT release~\cite{ref7}. Newer LLMs write differently, and markers such as ``it is important to'' may not persist across models, versions, or prompts, so the findings should be checked on multi-generator benchmarks such as M4~\cite{ref16}, MAGE~\cite{ref17}, and RAID~\cite{ref18}. The contribution is empirical: a controlled comparison of standard methods. All text is English, and each domain's human answers come from one source, so the classifiers partly learn source conventions. The visible artifacts do not drive the results (Section~\ref{sec:7}), but length is a strong cue in Open QA, and the perfect Medicine scores reflect a register difference built into the data. The length-matched test sets are small (110 answers in Medicine). The cross-domain analyses cover three classifiers and five splits of one dataset, and runtime was measured on one laptop with single-threaded encoding. Threshold recalibration needs labelled target-domain data, which a deployed detector may lack. Finally, Liang et al.~\cite{ref22} showed that GPT detectors flag writing by non-native English speakers as machine-generated more often, so none of these classifiers should be the sole basis for decisions about individuals.

\section{Conclusion}\label{sec:10}

Of five CPU-feasible classifiers for detecting ChatGPT text in five HC3 domains, TF-IDF+SVM is the strongest both in-domain (mean F1 0.978) and across domains (0.762). The TF-IDF lead holds after tuning and against a larger encoder, and TF-IDF models classify text about 100 times faster. Across domains, F1 falls sharply while AUC-ROC stays at about 0.89 to 0.90. A threshold re-tuned on 20 labelled target-domain answers recovers 38\% to 49\% of the F1 gap (27\% to 36\% without Open QA), and an oracle threshold 48\% to 58\%; the rest is lost ranking quality. Collection artifacts barely affect the results, but answer length drives much of the Open QA signal. Future work will test newer LLMs and multi-generator benchmarks, threshold adaptation without labelled target data, and multi-domain training.

\section*{Funding}
This research received no external funding.

\section*{Data and Code Availability}
HC3 is publicly available at \url{https://huggingface.co/datasets/Hello-SimpleAI/HC3}. The code, data splits, and result files are available at \url{https://github.com/fkriti/ai-text-detection-hc3}.

\section*{Disclosure of Interests}
The authors have no competing interests to declare that are relevant to the content of this article.

\section*{Use of Generative AI}
Generative AI tools (Claude, Anthropic) were used to help write the analysis code, run the experiments, and draft and edit the manuscript text. The authors reviewed and verified all code, results, and text and take full responsibility for the content of this article.

\end{document}